\PassOptionsToPackage{table,dvipsnames}{xcolor}
\documentclass[10pt,twocolumn,letterpaper]{article}

\usepackage[pagenumbers]{cvpr} %

\usepackage{subcaption}
\usepackage{booktabs}
\usepackage{multirow}
\usepackage{colortbl}
\usepackage{array}
\newcolumntype{H}{>{\setbox0=\hbox\bgroup}c<{\egroup}@{}}
\usepackage{overpic}
\usepackage{amsmath}
\usepackage{mathtools}
\usepackage{amssymb}
\usepackage{cancel}
\usepackage{amsthm}
\usepackage{bm}
\usepackage{xspace}

\theoremstyle{remark}

\graphicspath{{figs/imgs/}{figs/imgs/appendix/}}

\usepackage[normalem]{ulem}
\definecolor{revpink}{HTML}{DB2777}

\definecolor{revorange}{HTML}{EA580C}

\newcommand{\ourmethod}{VoronoiFlow\xspace}
\newcommand{\methodname}{\ourmethod}
\newcommand{\hmp}{SHMP\xspace}
\newcommand{\gmlf}{GMLF\xspace}
\newcommand{\skeldiff}{SkeletonDiffusion\xspace}
\newcommand{\skeldiffshort}{SkelDiff\xspace}

\definecolor{colorFirst}{rgb}{1.0, 0.78, 0.8}    %
\definecolor{colorSecond}{rgb}{1.0, 0.88, 0.75}  %
\definecolor{colorThird}{rgb}{1.0, 0.98, 0.75}   %

\def\identity{\mathbb{I}}

\def\epsi#1#2{#1{\boldsymbol{\epsilon}}^{#2}}

\def\pastvar#1{\textbf{X}_{#1}}
\def\futurevar#1{\textbf{Y}_{#1}}
\def\predfuturevar#1{\hat{\textbf{Y}}_{#1}}

\def\nsamples{N}
\def\pastwindow{P} %
\def\futurewindow{F}
\def\pose#1#2{{\textbf{p}}^{#1}_{#2}}

\def\numjoints{J}

\def\encnet{\mathcal{E}} %
\def\decnet{\mathcal{D}}

\def\flownet{f_\theta}
\def\latent{\boldsymbol{y}}
\def\predlatentbase{\hat{\boldsymbol{y}}}

\def\flowstate#1{\boldsymbol{y}_{#1}}
\def\cleanlatent{\boldsymbol{y}}
\def\predlatent{\hat{\boldsymbol{y}}}
\def\pastembedding#1{\boldsymbol{x}_{#1}}

\def\flowtime{\tau}
\def\vel#1{\boldsymbol{v}_{#1}}

\def\ncands{k}
\def\ntopwinners{w}
\def\candidx{i}
\def\wincand{i^*}
\def\winset{\mathcal{I}^*}
\def\odesteps{S}
\def\taugrid#1{\tau_{#1}}
\def\dtau#1{\Delta\tau_{#1}}
\def\gridpower{\rho}

\definecolor{pastgreen}{rgb}{0.0, 0.59019, 0.362745}
\definecolor{futurewhite}{rgb}{0.9431372,0.9431372, 0.9431372}
\definecolor{bluepred}{rgb}{0.0, 0.0, 0.960784}
\definecolor{futurewhite2}{rgb}{0.49,0.49, 0.49}
\definecolor{bluepred2}{rgb}{0.184,0.255, 0.533}
\definecolor{gtgray}{HTML}{8C8F96}
\definecolor{mmgtrose}{HTML}{B57C82}
\definecolor{predblue}{HTML}{3B62A0}
\definecolor{stretchred}{HTML}{DC2626}

\makeatletter\def\supp{Sup.~Mat\@ifnextchar.{}{.\@\xspace}}\makeatother %

\newcommand\blfootnote[1]{%
  \begingroup
  \renewcommand\thefootnote{}\footnote{#1}%
  \addtocounter{footnote}{-1}%
  \endgroup
}

\DeclareRobustCommand{\solidline}{\raisebox{0.5ex}{\rule{1.2em}{0.9pt}}}
\DeclareRobustCommand{\dashedline}{\raisebox{0.5ex}{\rule{0.34em}{0.9pt}\hspace{0.18em}\rule{0.34em}{0.9pt}\hspace{0.18em}\rule{0.34em}{0.9pt}}}
\DeclareRobustCommand{\dottedline}{{\color{gray}\raisebox{0.5ex}{\rule{0.12em}{0.9pt}\hspace{0.14em}\rule{0.12em}{0.9pt}\hspace{0.14em}\rule{0.12em}{0.9pt}\hspace{0.14em}\rule{0.12em}{0.9pt}\hspace{0.14em}\rule{0.12em}{0.9pt}}}}

\DeclareMathOperator*{\argmin}{arg\,min}

\definecolor{cvprblue}{rgb}{0.21,0.49,0.74}
\usepackage[pagebackref,breaklinks,colorlinks,allcolors=cvprblue]{hyperref}

\def\confName{CVPR}
\def\confYear{2027}

\title{VoronoiFlow: Diverse yet Realistic Human Motion Prediction via Multi-Hypothesis Flow Matching}

\author{
  Cecilia Curreli$^{1,2,*}$ \qquad Connor Lee$^1$ \qquad Ali Osman Ulusoy$^1$ \\
  $^1$Google \qquad $^2$Technical University of Munich \\
  {\tt\small cecilia.curreli@tum.de} \qquad {\tt\small \{connorlee, osmanulusoy\}@google.com} \\
  \vspace{-1.5em} %
}

\input{supp_labels}

\makeatletter
\renewcommand\paragraph{\@startsection{paragraph}{4}{\z@}{1.6ex \@plus 0.2ex \@minus 0.2ex}{-1em}{\normalfont\normalsize\bfseries}}
\makeatother

\begin{document}
\twocolumn[{
    \renewcommand\twocolumn[1][]{#1}%
    \maketitle
    \vspace{-0.75cm}
\begin{center}
\centering%
\captionsetup{type=figure}
\begin{minipage}[c]{\textwidth}
\begin{minipage}[c]{0.68\textwidth}
    \centering
    \includegraphics[width=\linewidth]{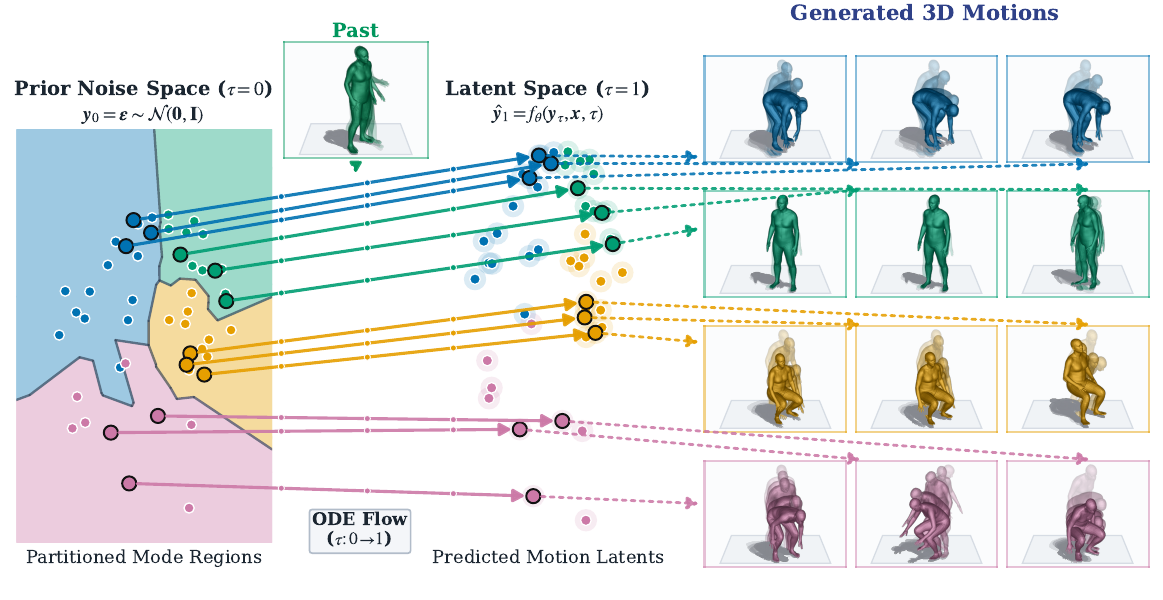}
\end{minipage}\hfill
\begin{minipage}[c]{0.32\textwidth}
    \centering
    \includegraphics[width=\linewidth]{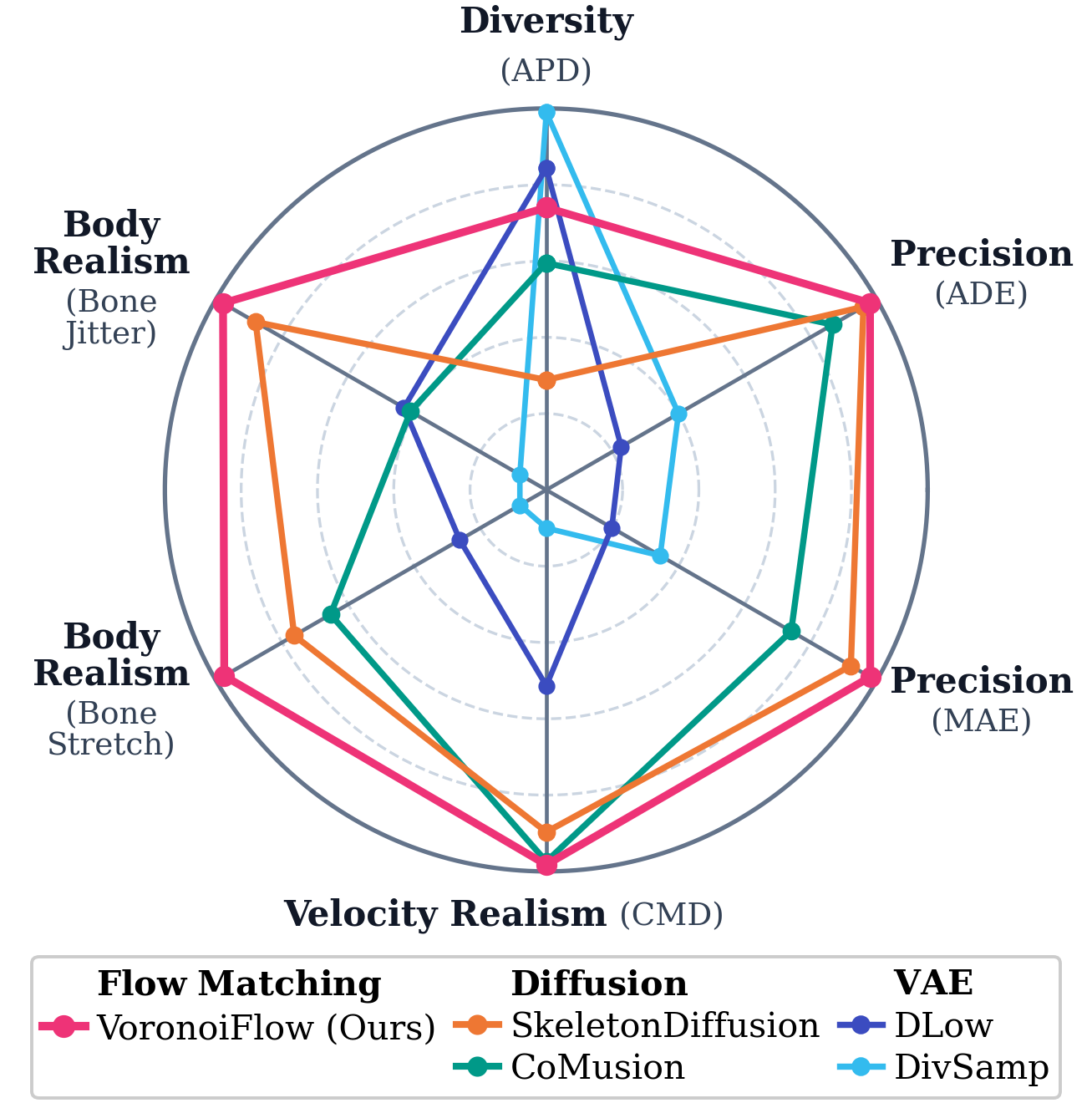}
\end{minipage}
\end{minipage}

\vspace{-0.2cm}
\captionof{figure}[VoronoiFlow overview and Pareto frontier on AMASS]{
 \textbf{\methodname generates substantially more diverse yet realistic \textcolor{bluepred2}{3D future motions} from a single observed \textcolor{pastgreen}{past}, advancing the \underline{diversity--realism} frontier of Stochastic Human Motion Prediction (\hmp) at equal or better \underline{precision}.}
Our multi-hypothesis flow matching naturally partitions the prior noise space into mode regions, mirroring the Voronoi tessellation that appears in latent space when dealing with multiple futures.  
Diversity therefore comes from covering distinct modes, including rare ones, and realism is preserved because no region is pulled toward a compromise between modes.
}
\label{fig:teaser}
\end{center}
\vspace{-0.02cm}

}]
\blfootnote{$^*$Work conducted during an internship at Google.}

\begin{abstract}
Stochastic Human Motion Prediction (SHMP) forecasts a diverse set of realistic motions from a single past motion. 
Current diffusion methods generate diverse motions at the cost of severe bone stretching and jitter, while flow matching yields realistic motions but suffers from low diversity. We present \textbf{\ourmethod}, a latent flow matching approach that advances the Pareto frontier, reducing stretching by up to 40\% while increasing diversity, by relaxing the flow matching objective across multiple winning hypotheses.
We show that this relaxation partitions the noise space into contiguous regions, including rare modes, with each mapped by learned flow onto the Voronoi cell of a future mode. 
Changing only the training objective, our method works on pretrained latent spaces without hyperparameter tuning, improving diversity and realism while cutting training time by up to 64\%.
\ourmethod achieves the best diversity--realism trade-off on AMASS, Human3.6M, zero-shot 3DPW, and our new long-horizon benchmark on Ego-Exo4D, and enables few-step inference with up to 93\% fewer function evaluations than flow matching without retraining.
\end{abstract}

\vspace{-0.8mm}
\section{Introduction}

Forecasting 3D human motion from past observations is critical for applications like autonomous driving~\cite{paden2016survey}, healthcare~\cite{taylor2020intelligent}, content generation~\cite{zhu2023human,li2026frankenmotion}, human-robot collaboration~\cite{doi:10.1177/0278364919859436}, and virtual world simulations~\cite{mendonca2023structured}. As human movement is inherently stochastic, downstream applications benefit from predicting multiple plausible futures~\cite{NEURIPS2024_4620a665, doi:10.1177/0278364920917446}. Stochastic Human Motion Prediction (SHMP) seeks to generate multiple diverse and realistic future motion sequences from a single past trajectory.

Existing methods, including VAEs~\cite{dang2022diverse}, diffusion~\cite{suncomusion}, and flow matching~\cite{Gaussmix_Ma_2026_CVPR}, suffer from a fundamental trade-off between \textit{diversity} and \textit{physical realism}. This stems from a core supervision asymmetry: while the future is multimodal, datasets provide only a single realized future per past sequence. Standard objectives penalize alternative predictions, forcing models to average diverse modes (reducing diversity)~\cite{Gaussmix_Ma_2026_CVPR}, or, when relaxed across samples, inflate diversity metrics at the cost of  unrealistic motions and limb deformations~\cite{barquero2023belfusion, curreli2025nonisotropic, suncomusion, curreli2026equifusion, dang2022diverse, mao2021generating}. Recent works attempt to bypass this trade-off via complex noise priors~\cite{curreli2025nonisotropic, Gaussmix_Ma_2026_CVPR}; however, this misdiagnoses the issue. As generative models already possess the mathematical capacity to map isotropic Gaussian priors to arbitrary multimodal targets: we show that multimodal diversity is not a property of the prior, but an emergent property of the training objective. %

Rather than forcing a single noise vector to average diverse futures, our approach, \textit{\ourmethod}, relaxes the flow matching objective with multiple hypotheses and backpropagates gradients only through a few noise samples that minimize it. We show that for a given past the latent space tessellates into Voronoi cells representing distinct future modes, and invertible ODE flow mirrors the tessellation in noise space creating contiguous mode regions. This partition ensures that rare, low-probability modes retain dedicated territory in the noise space rather than being averaged out. As each noise region is supervised by a single mode, we eliminate cross-mode gradient conflicts that would otherwise distort physical skeletal structure. Training trajectories flowing from these regions do not cross between modes, leading to straighter inference. As a result, \ourmethod generates physically plausible, highly diverse motions and enables high-fidelity, few-step inference without requiring expensive path-straightening techniques like Reflow~\cite{liu2023flow}.

\noindent Our contributions are as follows:

\begin{enumerate}
\item \textbf{\ourmethod:} a latent flow matching framework in which diversity and realism emerge from the training objective: we prove that, under clean-target multi-hypothesis relaxation, flow preimages of Voronoi cells specialize to modes (Proposition~1, \cref{sec:method:voronoi}).
\item \textbf{Efficient Training and Inference:} \ourmethod{} needs 3$\times$ fewer training hypotheses than relaxed diffusion baselines and
77\% fewer function evaluations than the flow matching baseline~\cite{Gaussmix_Ma_2026_CVPR} by default and 93\% fewer in the few-step regime.
\item \textbf{A Drop-In Replacement for Latent Diffusion:} keeping the pretrained autoencoder and denoiser network of latent diffusion models~\cite{curreli2025nonisotropic, curreli2026equifusion, barquero2023belfusion} and changing only the training objective, \ourmethod{} consistently increases diversity and improves realism while largely preserving precision. It also reduces generative training time by 45--64\% and, in the few-step regime, sampling time by 23--30\% compared to each diffusion counterpart.
\item \textbf{Diverse yet Realistic Forecasts on Existing and New Benchmarks:} \ourmethod{} achieves the best trade-off between diversity and realism on AMASS, Human3.6M, zero-shot 3DPW, and Ego-Exo4D, which we introduce as a long-horizon (2\,s$\to$6\,s) benchmark for SHMP.
\end{enumerate}

\label{sec:intro}

\vspace{-0.1cm}
\section{Related Work}
\label{sec:relatedwork}
\paragraph{Stochastic Human Motion Prediction}
\label{sec:relatedwork:hmp}
Prior works use GANs~\cite{barsoum2018hp, kundu2019bihmp, liu2021aggregated}, VAEs~\cite{walker2017pose, yan2018mt, cai2021unified, mao2021generating, gu2024learning,
dang2022diverse, yuan2020dlow, xu2022diverse}, diffusion~\cite{barquero2023belfusion,
curreli2025nonisotropic, suncomusion, curreli2026equifusion, saadatnejad2023generic, wei2023human} and, recently, flow matching~\cite{Gaussmix_Ma_2026_CVPR}.
To increase diversity, some works \cite{barquero2023belfusion, curreli2025nonisotropic, suncomusion, curreli2026equifusion, dang2022diverse, mao2021generating} relax the training objective by generating  $k$ candidate predictions and backpropagating only the one nearest to ground truth. 
However, this boost in diversity comes at the cost of unrealistic predictions, which 
VAEs and diffusion models attempt to mitigate via ad-hoc regularization~\cite{dang2022diverse, mao2021generating}, refinement~\cite{suncomusion} or complex priors~\cite{curreli2025nonisotropic, barquero2023belfusion,ICLR2026_43e2e439}. 
Some methods preserve bone length by adopting \textit{constrained} data parametrizations, i.e., assuming a consistent skeletal parametrization~\cite{Gaussmix_Ma_2026_CVPR} or bone lengths from the
past~\cite{curreli2026equifusion}. However, they place each joint relative to its parent, so a single occluded joint leaves all joints further along the limb undefined.
In this paper, we focus on more versatile unconstrained 3D joint prediction, where joints remain well defined under missing-joint occlusion and across upstream pose estimators~\cite{Shin_2024_CVPR, Zhu_2023_ICCV}.

\vspace{-0.03cm}
\paragraph{Flow Matching}
\label{sec:relatedwork:fm}

Flow matching (FM)~\cite{lipman2023flow, liu2023flow} and diffusion~\cite{ho2020denoising, song2021scorebased} are equivalent up to noise schedule, parameterization, and loss weighting~\cite{kingma2023understanding, gao2025diffusion}, but unlike the stochastic (or deterministic DDIM~\cite{song2020denoising}) denoising Markov chain of diffusion, FM interpolates linearly between noise and data and generates by deterministic ODE integration. 
Though each training path is straight, paths of different noise--data pairs intersect, so learned trajectories bend~\cite{liu2023flow}. They require finer integration steps to not miss the bending~\cite{Gaussmix_Ma_2026_CVPR, cuba2025flowmotion}, or a second training stage via Reflow~\cite{liu2023flow} or distillation~\cite{fu2025moflow}. 
AlignFlow~\cite{ICLR2026_d74e5955} avoids crossings via a convex solver on static, unconditional data, while our relaxed objective pairs noise regions with future modes, so training paths of different modes do not cross, in a single solver-free training stage.
Most FM models for video~\cite{polyak2024movie, wang2026flowmotion, kong2024hunyuanvideo, zheng2025open} and text-to-motion~\cite{motionhiflow2026} regress the velocity, while latent diffusion~\cite{rombach2022highresolution, barquero2023belfusion, curreli2025nonisotropic} and recent FM~\cite{feng2026on, Li_2026_CVPR} regress the clean target to increase training stability~\cite{han2026selfconsistent}, mostly with the equivalent velocity loss~\cite{esser2024scaling, Li_2026_CVPR},  whose weight grows unbounded near the data and must be clipped~\cite{Li_2026_CVPR}. Here, we use an unweighted clean loss that drops this weight ~\cite{cuba2025flowmotion, fu2025moflow}.
In \hmp{}, \gmlf~\cite{Gaussmix_Ma_2026_CVPR} uses a Gaussian-mixture prior, but its unrelaxed objective~\cite[Eq.~(9)]{Gaussmix_Ma_2026_CVPR} heads towards the conditional mean (see \cref{sec:method:objective_relaxation} and \cref{sec:experiments}).

\paragraph{Multiple-hypothesis learning}
\label{sec:relatedwork:mhl}
The relaxation of \hmp{} to multiple hypotheses originates in Multiple Choice Learning (MCL)~\cite{guzmanrivera2012multiple, lee2016stochastic} and was later applied to VAEs~\cite{bhattacharyya2018accurate} and GANs~\cite{gupta2018social}.
The roots of our work lie in Rupprecht et al.~\cite{rupprecht2017learning}, who prove that under an $L_2$ loss MCL predictors converge to the conditional means of a Voronoi tessellation in the output space. But in MCL the number of predictor heads $k$ is fixed, so the number of inference samples $N$ is fixed with it, while we sample noise to obtain arbitrary $N$. 
Extending their proof, we resample noise at every step, pull the Voronoi cells back through invertible ODE flow into contiguous noise regions (\cref{sec:method:voronoi}), decoupling $k$ from $N$.
Indeed, unrelaxed FM toward finitely many points leads to a single static partition of the noise space~\cite{pierret2026tessellations}, while our partitioning extends to changing conditioning input.
IMLE~\cite{li2018implicit, li2020multimodal} applies the same relaxation, but does so aiming for one-step inference and suffers from decreased fidelity as test samples may come from unsupervised regions~\cite{vashist2024rejection}.
We instead supervise multiple winners among independent hypotheses to increase supervision at mode boundaries, but do not decrease the winners during training~\cite{makansi2019overcoming}.
For pedestrian trajectories, MoFlow~\cite{fu2025moflow} relaxes FM over jointly predicted, correlated trajectories and distills it with IMLE in a second stage, with fixed heads.

\section{Method}
\label{sec:method}

We first present the problem setup and then \ourmethod with its training objective. We then show that our multiple hypotheses relaxation partitions the noise space into regions that yield diverse \textit{and} realistic predictions.

\subsection{Problem Formulation}
\label{sec:method:problem_def}
The \hmp task takes as input a past sequence of $\pastwindow$ poses and predicts multiple corresponding futures of $\futurewindow$ poses:
\begin{equation}
\begin{aligned}
  \pastvar{} &= \left[\pose{}{1-\pastwindow}, \dots, \pose{}{0}\right],\quad
  \futurevar{} &= \left[\pose{}{1}, \dots, \pose{}{\futurewindow}\right]
\end{aligned}
\label{eq:problem_def}
\end{equation}
where $\pose{}{t} \in \mathbb{R}^{\numjoints \times 3}$ denotes the 3D positions of $\numjoints$ body joints at frame $t$, with $t = 0$ the present frame.
The SHMP task is to predict $\nsamples$ diverse and realistic futures $\predfuturevar{}^{(1)}, \dots, \predfuturevar{}^{(\nsamples)}$. Since the dataset provides only a single realization $\futurevar{} \sim p(\futurevar{} \mid \pastvar{})$ per past, we must learn, without explicit multimodal supervision, a distribution $\hat{p}(\futurevar{} \mid \pastvar{})$ whose samples realistically cover the modes of $p(\futurevar{} \mid \pastvar{})$.

\subsection{Latent Flow Matching}

Our method is agnostic to the choice of latent space, e.g. two-dimensional~\cite{curreli2025nonisotropic} or equivariant latent spaces~\cite{curreli2026equifusion}. As such, it can serve as a drop-in replacement for \textit{any} diffusion denoiser or flow matching network.
We train a flow network in latent space for conditional generation. During training, data ($\pastvar{}$, $\futurevar{}$) is encoded to latent space variables $\pastembedding{}=\encnet(\pastvar{})$ and $\latent=\encnet(\futurevar{})$ via a frozen encoder $\encnet$. At deployment, latent predictions $\predlatentbase$ are mapped back to motion space $\predfuturevar{} = \decnet(\predlatentbase)$ with frozen decoder $\decnet$.

\paragraph{Linear Velocity Flow Matching}
We follow linear flow matching ~\cite{esser2024scaling, NEURIPS2024_f0d629a7}, which linearly interpolates between 
Gaussian noise $\flowstate{0} = \epsi{}{} \sim \mathcal{N}(\mathbf{0}, \identity)$ at $\flowtime = 0$ and the clean future latent $\latent$ at $\flowtime = 1$, and trains the flow network $\flownet$ to regress the velocity $\vel{}=\cleanlatent - \epsi{}{}$ of the curve $\flowstate{\flowtime}$:
\begin{align}
  \flowstate{\flowtime} &= \flowtime \cleanlatent + (1 - \flowtime)\epsi{}{},
  \label{eq:flow_path} \\
  \mathcal{L}_{\text{vel}}(\theta) &= \mathbb{E}_{\pastembedding{}, \cleanlatent, \flowtime, \epsi{}{}} \left[ \left\| \flownet(\flowstate{\flowtime}, \pastembedding{}, \flowtime) - \vel{} \right\|_2^2 \right].
  \label{eq:vel_loss}
\end{align}
At inference, noise $\flowstate{0}$ is integrated with Euler steps $\flowstate{\taugrid{s+1}} = \flowstate{\taugrid{s}} + \dtau{s} \, \flownet(\flowstate{\taugrid{s}}, \pastembedding{}, \taugrid{s})$ on a grid $\mathcal{G} = \{\taugrid{s}\}_{s=0}^{\odesteps-1}$, at a cost of $\odesteps - 1$ function evaluations (NFE).

\begin{figure*}[t]
    \vspace{-12pt}
    \centering
    \includegraphics[width=\linewidth]{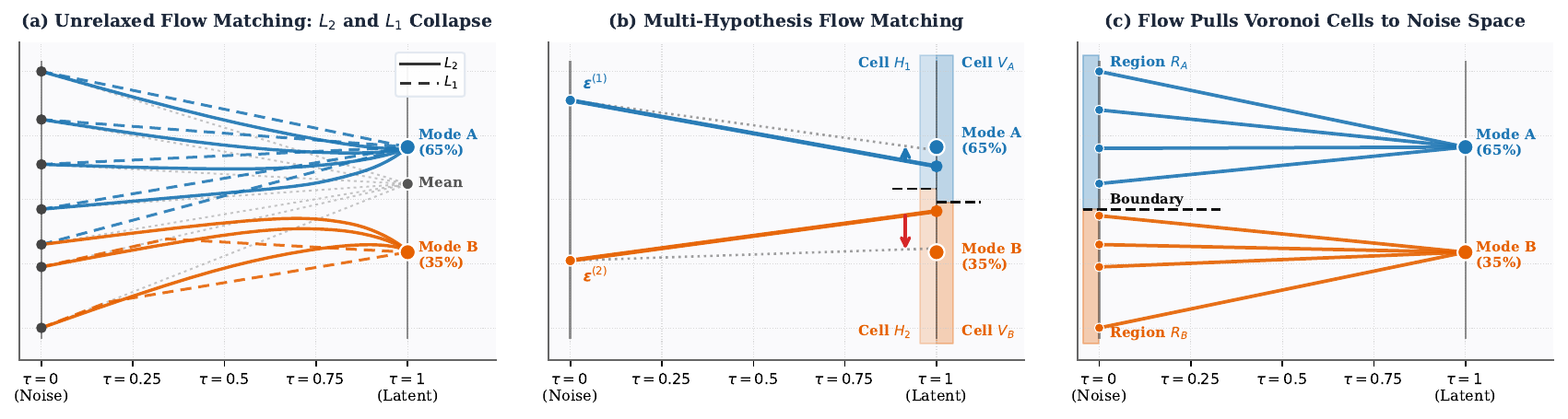}
    \vspace{-0.57cm}
\caption[Our flow matching approach \methodname naturally creates mode regions in the prior noise space: Voronoi Mode Cells in latent space flow back to noise space into contiguous mode regions.]{\textbf{Our flow matching approach \methodname naturally forms mode regions in the standard Gaussian prior $\mathcal{N}(\mathbf{0}, \identity)$: Voronoi mode cells in latent space flow back to noise space.}
\textbf{(a)} Unrelaxed flow matching (\cref{eq:vel_loss,eq:clean_loss}) fails on multimodal futures: $L_2$ loss (\solidline) pulls all trajectories toward an invalid conditional mean (\dottedline) before turning sharply near $\flowtime \to 1$, while $L_1$ (\dashedline) collapses toward the median and starves minority Mode~B.
\textbf{(b)} Relaxing the flow matching objective with $\ncands$ noise draws $\epsi{}{(\candidx)}$ (\cref{eq:best_of_k_loss}) pulls only the closest hypothesis towards the target mode, aligning the hypothesis cells ($H_1, H_2$) with the Voronoi mode cells ($V_A, V_B$).
\textbf{(c)} Invertible ODE flow transports the mode cells of the latent space in noise space as contiguous mode regions ($R_A, R_B$) (\cref{eq:voronoi_preimages}): diversity increases because rare mode regions are expanded (Mode~B) and trajectories no longer bend between modes, enabling accurate few-step Euler inference.}
    \label{fig:method}
    \vspace{-0.25cm}
\end{figure*}

\paragraph{Clean Latent Prediction}
In our setting, regressing the velocity accumulates errors that distort bones (\cref{tab:ablation_amass}).  We therefore regress the clean latent directly  with the \textit{$\latent$-loss}
\begin{align}
  \mathcal{L}_{\text{clean}}(\theta) &= \mathbb{E}_{\pastembedding{}, \cleanlatent, \flowtime, \epsi{}{}} \left[ \left\| \flownet(\flowstate{\flowtime}, \pastembedding{}, \flowtime) - \cleanlatent \right\|_n^n \right],
  \label{eq:clean_loss}
\end{align}
with $n \in \{1, 2\}$.
Unlike the velocity loss $(1 - \flowtime)^{-2}\|\flownet - \cleanlatent\|_2^2$ equivalent to \cref{eq:vel_loss},  here time-dependent weighting diverging as $\flowtime \to 1$ is removed (\cref{sec:relatedwork:fm}), and using the $L_1$ loss instead of $L_2$ further improves body realism (\cref{tab:ablation_amass}).
At inference, the velocity follows from the network output:
\begin{equation}
  \flowstate{\taugrid{s+1}} = \flowstate{\taugrid{s}} + \dtau{s} \, \frac{\flownet(\flowstate{\taugrid{s}}, \pastembedding{}, \taugrid{s}) - \flowstate{\taugrid{s}}}{1 - \taugrid{s}}.
  \label{eq:euler_step_clean}
\end{equation}
\paragraph{Training on Discrete Flow}
Flow matching samples continuous flow times $\flowtime \in [0, 1]$ during training and discretizes at inference. This introduces a domain shift between training and inference when targeting small inference steps $\odesteps$, wasting capacity on flow times never queried at inference. 
To eliminate this mismatch, we train directly on the solver grid $\mathcal{G}$, reducing limb jitter by 17\% (see \cref{tab:ablation_amass}). We map continuous time samples $\flowtime\sim p(\flowtime)$ to the nearest grid node:
\begin{equation}
\label{eq:warped_discrete_grid}
    \bar{\flowtime} = \argmin_{\taugrid{s} \in \mathcal{G}} |\flowtime - \taugrid{s}|, \quad \taugrid{s} = 1 - \big(1 - \tfrac{s}{\odesteps - 1}\big)^{\gridpower}
\end{equation}
where the grid warping factor $\gridpower$~\cite{song2020denoising,karras2022elucidating} concentrates nodes near $\flowtime = 1$  to maintain accuracy where intra-mode refinement happens (see \cref{sec:method:regularity}). We use $\gridpower=2$ and draw training flow times from a logit-normal distribution before snapping them, like inference nodes, to the grid (\supp).

\subsection{Multi-Hypothesis Flow Matching}
\label{sec:method:objective_relaxation}

Existing datasets contain a single realized future and past pair. However, similar pasts recur with $M$ distinct futures, inducing an $M$-modal conditional distribution $p(\cleanlatent \mid \pastembedding{})$. We show that standard objectives average these modes, and that a suitably relaxed objective allows diversity.

\paragraph{Unrelaxed Flow Matching on Multimodal Data Causes Mode Collapse} 
In  a training step, given a past $\pastembedding{}$ (\cref{fig:method}a),  a noise sample $\flowstate{0} = \epsi{}{} \sim \mathcal{N}(\mathbf{0}, \identity)$ is placed at the beginning of the straight flow path ($\flowtime = 0$), while the dataset contains two ground truth futures $\cleanlatent$ symbolizing different modes ($\flowtime = 1$), e.g. walking left as Mode~A and right as Mode~B. \cref{eq:vel_loss} forces the flow trajectory to head toward an unrealistic average of modes and turn sharply near $\flowtime \to 1$ to separate into the current target: the $L_2$ objective initially pushes every noise sample towards the conditional mean $\mathbb{E}[\cleanlatent \mid \pastembedding{}]$~\cite{mathieu2016deep, liu2023flow}.  In practice, this late turn hinders inference integration, leaving predictions clustered near the mean and collapsing ensemble diversity.
Similarly, with an $L_1$ objective the trajectories collapse towards the conditional median: the flow bends at an earlier point toward the dominant mode leaving  minority modes underrepresented. 

\paragraph{Relaxation Prevents Mode Collapse} 
Continuing the example in \cref{fig:method}b, suppose we draw two noise samples from $\mathcal{N}(\mathbf{0}, \identity)$ when the training target is Mode~B.
To avoid collapse, we select the trajectory that ends closer to Mode~B and update our flow network to pull that specific trajectory closer to Mode~B, leaving the other trajectory untouched so it can capture Mode~A when a Mode~A sample arrives in a new iteration. In this way, candidate trajectories specialize across modes rather than being pulled toward a single compromise, which we formulate as multi-hypothesis relaxation within deterministic flow matching.
For each training pair $(\pastvar{}, \futurevar{})$ and sampled flow time $\flowtime$, we draw $\ncands \ge 1$ noise samples $\epsi{}{(\candidx)} \sim \mathcal{N}(\mathbf{0}, \identity)$, form the corresponding latent hypotheses $\predlatent^{(\candidx)} = \flownet(\flowstate{\flowtime}^{(\candidx)}, \pastembedding{}, \flowtime)$, and select the hypothesis $\wincand$ closest to the clean latent $\cleanlatent$:
\begin{equation}
  \wincand = \argmin_{\candidx \in \{1, \dots, \ncands\}} \left\| \predlatent^{(\candidx)} - \cleanlatent \right\|_n.
  \label{eq:best_of_k}
\end{equation}
We backpropagate the loss only through the winning hypothesis $\wincand$, defining the  relaxed objective~\cite{fan2017point}:
\begin{equation}
  \mathcal{L}_{\ncands}(\theta) = \mathbb{E}_{\pastembedding{}, \cleanlatent, \flowtime, \epsi{}{}} \!\bigg[ \left\| \predlatent^{(\wincand)} - \cleanlatent \right\|_n^n \bigg].
  \label{eq:best_of_k_loss}
\end{equation}

\subsection{Emergent Mode Regions in Noise Space}
\label{sec:method:voronoi}
We show why the relaxed objective yields both diversity and realism: contiguous regions emerge in the noise space, each mapped by the learned flow onto the Voronoi cell of a future mode (\cref{fig:teaser}), a paradigm we term \textbf{\ourmethod}.

\paragraph{Implicit Voronoi Tessellation of the Latent Space}
Rupprecht et al.~\cite{rupprecht2017learning} show that for a $\ncands$-head predictor with $\ncands$ deterministic hypotheses $\predlatent^{(\candidx)} = \flownet^{(\candidx)}(\pastembedding{})$ minimizing the relaxed objective in \cref{eq:best_of_k_loss} with $n = 2$ makes each Voronoi site $\predlatent^{(\candidx)}$ the conditional mean of the ground-truth futures $\cleanlatent$ in its hypothesis Voronoi cell $H_{\candidx}$ (cells $H_1, H_2$ in \cref{fig:method}b):
\begin{align}
    H_{\candidx} = \{\cleanlatent : \|\predlatent^{(\candidx)} - \cleanlatent\|_2 \le \|\predlatent^{(\candidx')} - \cleanlatent\|_2 \;\forall \candidx'\}.
\end{align}
For us, this holds for the hypotheses $\predlatent^{(\candidx)} = \flownet(\epsi{}{(\candidx)}, \pastembedding{}, \tau=0)$ when the past $\pastembedding{}$ and the $\ncands$ noise draws $\epsi{}{(\candidx)}$ are fixed.
However, unlike MCL (\cref{sec:relatedwork:mhl}), whose $\ncands$ fixed heads cannot generate $\nsamples \neq \ncands$ samples at inference, in \cref{eq:best_of_k_loss} we resample the noise draws $\epsi{}{(\candidx)}$ at every training iteration. Thus the cells $H_{\candidx}$ obtained from the noise are transient and index $\candidx$ meaningless across steps: in \cref{fig:method}b, $H_1$ and $H_2$ hold only for the current draws $\epsi{}{(1)}, \epsi{}{(2)}$. To track specialization across iterations, we introduce fixed mode Voronoi cells ($V_A, V_B$ in \cref{fig:method}b) anchored to the $M$ modes of $p(\cleanlatent \mid \pastembedding{})$:
\begin{equation}
V_m = \{ \cleanlatent : \|\cleanlatent - \boldsymbol{s}_m\|_n \le \|\cleanlatent - \boldsymbol{s}_j\|_n \ \forall j \neq m \}, \label{eq:mode_voronoi}
\end{equation}
where $\boldsymbol{s}_m$ is the Voronoi site of mode $m$ and each ground-truth future $\cleanlatent$ is an individual realization within one cell $V_m$ rather than a fixed site. What specializes across training is therefore not a head $\candidx$ to $H_{\candidx}$, but a preimage region $R_m$ of noise space to each mode cell $V_m$ (\cref{fig:method}c). As the learned flow is nonlinear, the regions $R_m$ are not Voronoi cells of the noise space, but the flow map is a homeomorphism and thus preserves their contiguity:

\medskip\noindent\textbf{Proposition 1 (Flow Preimages of Voronoi Cells Specialize to Modes).} %
\textit{For a fixed past $\pastembedding{}$ with $M$ well-separated modes in Voronoi cells $V_m$ and an invertible ODE flow~\cite{chen2018neural} on $[0, 1)$ that keeps predictions in their cell, the contiguous preimage regions $R_m$ of $V_m$ partition $\mathcal{N}(\mathbf{0}, \identity)$, and minimizing \cref{eq:best_of_k_loss} for $n = 2$ lets the $\flowtime = 0$ predictions in each $R_m$ specialize to mode site $\boldsymbol{s}_m$}
\begin{gather}
\label{eq:voronoi_preimages}
\mathbb{E}\big[\predlatent^{(\wincand)} \;\big|\; \epsi{}{(\wincand)} \in R_m\big]
= \boldsymbol{s}_m + O(\delta), \\
\boldsymbol{s}_m = \mathbb{E}\big[\cleanlatent \;\big|\; \pastembedding{},\, \cleanlatent \in V_m\big], \label{eq:site_mean}
\end{gather}
\textit{where $\epsi{}{(\wincand)}$ denotes the noise draw of the winning hypothesis $\wincand$ of \cref{eq:best_of_k}, and $\delta = e^{-\ncands q_{\min}}$ is an upper bound on the probability of a wrong assignment, with $q_{\min}$ the smallest prior probability $\mathbb{P}(\epsi{}{} \in R_m)$ of a noise region. For $n = 1$, predictions instead specialize to the intra-mode median $\boldsymbol{s}_m = \operatorname{med}(\cleanlatent \mid \pastembedding{}, \cleanlatent \in V_m)$. Proof in \supp.} 

\medskip\noindent While Proposition~1 is stated at $\flowtime = 0$, on training paths with small $\flowtime$ the noise dominates the target, so the loss specializes the flow network to the target's mode for each noise draw, which continuity carries to $\flowtime = 0$, and at large $\flowtime$, inputs lie near $V_m$, so updates only refine within it. With larger $\ncands$, wrong assignments diminish for frequent modes but persist for rare modes: when a target from a rare mode $\cleanlatent \in V_m$ arrives and all $\ncands$ noise draws miss its small noise region $R_m$, a hypothesis from a boundary region $R_j$ ($j \neq m$) is pulled toward $V_m$ and the rare mode's noise region expands. Thus, for equally separated modes, mode $m$ keeps a noise region of non-zero prior probability $\mathbb{P}(\epsi{}{} \in R_m)$ whenever  
\begin{equation}
  \ncands \ge 1 + M \ln \frac{p_{\max}}{p_m},
  \label{eq:coverage}
\end{equation}
where $p_m$  is the data frequency of mode $m$ and $p_{\max}$ the one of the most frequent mode. 
This explains our increased diversity: with a suitable $\ncands$, rare modes receive dedicated prior probability~\cite{li2018implicit, li2020multimodal, letzelter2024winner}.

\subsection{\ourmethod Supervises Mode Boundaries}
\label{sec:method:regularity}
Having partitioned the noise space into mode regions, we now supervise their boundaries and show how this partition enables efficient (23-NFE) and few-step (7-NFE) inference.

\begin{figure*}[t]
    \centering
    \vspace{-16pt}
    \includegraphics[width=\textwidth]{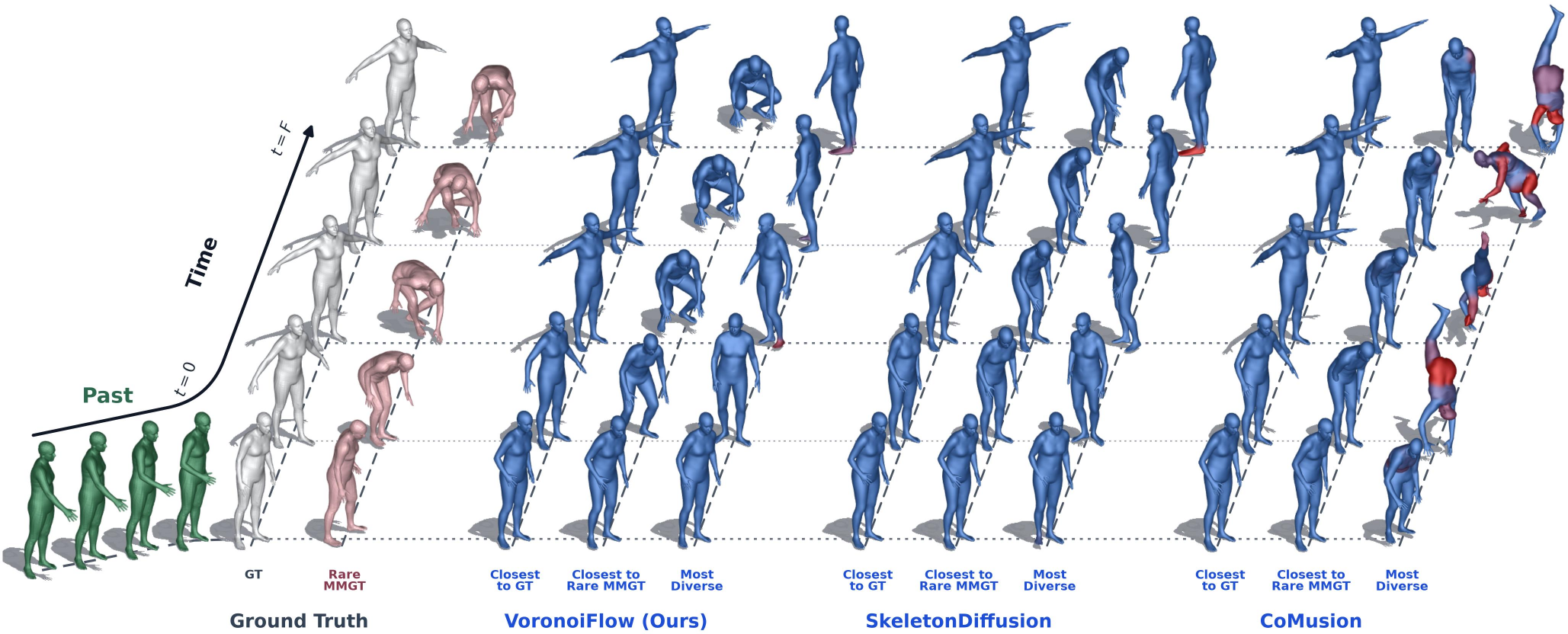}
    \vspace{-12pt}
    \caption[Qualitative comparison on AMASS]{\textbf{Qualitative comparison on AMASS: \ourmethod{} covers rare and diverse modes without the mode collapse or limb stretching of \skeldiff{} and CoMusion.} Given the observed \textcolor{pastgreen}{\textbf{past}}, the \textcolor{mmgtrose}{\textbf{rare multimodal GT (MMGT)}} is chosen as the least frequent MMGT motion alongside the primary \textcolor{gtgray}{\textbf{GT}}. 
     For each method we find the closest \textcolor{predblue}{\textbf{forecasts}}  among $\nsamples{=}50$, details in \supp.
    }
    \label{fig:qualitative}
    \vspace{-10pt}
\end{figure*}

\paragraph{Multiple Winning Hypotheses.}
\looseness=-1 As $\flownet$ is continuous for any training loss, noise samples near the boundary between adjacent mode regions $R_m$ (dashed line in \cref{fig:method}c) map to motions bridging two modes. Real motions rarely fall in this gap between modes: In \cref{eq:best_of_k_loss}, boundary draws are seldom selected for supervision~\cite{vashist2024rejection}, resulting e.g. in higher bone stretching, \cref{tab:ablation_amass}. To supervise these boundaries, we  generalize \cref{eq:best_of_k_loss} to  $\ntopwinners$ closest hypotheses and average their loss:
\begin{gather}
  \winset = \operatorname*{arg\,min}_{|\mathcal{I}| = \ntopwinners} \; \sum_{\candidx \in \mathcal{I}} \left\| \predlatent^{(\candidx)} - \cleanlatent \right\|_n, \label{eq:top_m_set} \\
  \mathcal{L}_{\ncands, \ntopwinners}(\theta) = \mathbb{E}_{\pastembedding{}, \cleanlatent, \flowtime, \epsi{}{}} \!\left[ \frac{1}{\ntopwinners} \sum_{\candidx \in \winset} \left\| \predlatent^{(\candidx)} - \cleanlatent \right\|_n^n \right]. \label{eq:top_m_loss}
\end{gather}
In practice, we choose $\ntopwinners = 2$, inducing a 2nd-order Voronoi tessellation~\cite{rupprecht2017learning}, with less bone stretching (\cref{tab:ablation_amass}). 
Proposition~1 extends to $\ntopwinners = 2$ (proof in \supp). 
The first winner behaves as in \cref{eq:best_of_k}. The second winner depends on how many draws hit the target's region $R_m$: with two or more it adds a second intra-mode update, with exactly one it comes from a neighboring region near the boundary and supervises that boundary, a case that does not exist for $\ntopwinners = 1$. 
If no draw hits $R_m$, both winners are wrong assignments, as in \cref{sec:method:voronoi}. With $\ncands / \ntopwinners \geq M$, each region receives on average $\ntopwinners$ draws per step, so both winners usually come from the target's region while keeping the coverage of \cref{eq:coverage}. With fewer draws, the second winner often comes from another mode's region and is pulled toward the target, merging neighboring modes. 
In practice, $M$ is not known so we heuristically choose $\hat{M}$ for each dataset (\eg, $\hat{M} = 8$ on AMASS).
Notably, we only need up to $\ncands = 16$ to achieve superior performance to latent diffusion approaches~\cite{barquero2023belfusion, curreli2025nonisotropic, curreli2026equifusion} which require $\ncands = 50$, reducing generative training time by $45\%$ (\cref{tab:fast}). 
We train using the $L_1$ loss ($n = 1$) as its unit-norm gradients pull less than $L_2$ under wrong assignments (\cref{fig:method}c, \cref{tab:ablation_amass}, \supp).
\paragraph{Trajectory Straightness and Fast Inference.}
When ODE trajectories bend sharply across $\flowtime \in [0, 1]$, as in unrelaxed flow matching (\cref{fig:method}a), they make coarse Euler steps leave the latent manifold and cause unrealistic predictions, often compensated by a large number of integration steps or a second straightening training stage (\cref{sec:relatedwork:fm}).  
In our approach, by Proposition~1, each noise draw commits to its mode already at $\flowtime = 0$ (\cref{fig:method}c), meaning that training paths of different modes no longer cross. At inference, avoiding trajectory bending between mode regions yields overall straighter paths across $[0, 1)$ and leaves only intra-mode refinement near $\flowtime \to 1$, where our warped grid (\cref{eq:warped_discrete_grid}) concentrates nodes. This suffices for $23$~NFE or $7$~NFE of Euler integration ($77\%$ or $93\%$ less than \gmlf; \cref{tab:ablation_amass,fig:inference_efficiency}, additional analysis \cref{fig:supp_straightness} in \supp).

\section{Results}
\label{sec:experiments}
\subsection{Experiment Setup}

\paragraph{Datasets} 

We evaluate on AMASS~\cite{mahmood2019amass} and Human3.6M~\cite{Ionescu2014}, following the evaluation protocols standardized in prior work~\cite{yuan2020dlow, barquero2023belfusion, suncomusion, chen2023humanmac, curreli2025nonisotropic, curreli2026equifusion}. We present zero-shot evaluations on 3DPW~\cite{vonMarcard2018} dataset, forecasting 2\,s future trajectories on a past of 0.5\,s at 60\,fps. 
We also evaluate on Ego-Exo4D~\cite{Grauman_2024_CVPR} and contribute the first SHMP benchmark on this dataset. While egocentric data is not directly applicable,~\cite{patel2025uniegomotion} fitted SMPL~\cite{SMPL_2015} meshes to it, yielding the same exocentric format as AMASS. We evaluate a 6\,s forecast for 2\,s of past context at 10\,fps (details in \supp).

\paragraph{Metrics} 
We generate $N=50$ forecasts per input past, and evaluate using standard metrics~\cite{yuan2020dlow, barquero2023belfusion, curreli2025nonisotropic}: diversity measures the mean distance among forecasts, precision the error of the forecast closest to the GT, and its multimodal counterpart the same error for the artificial multimodal GT. Realism is measured on a velocity distribution level by CMD~\cite{barquero2023belfusion} and on a structural body level (body realism) via stretching and jitter~\cite{curreli2025nonisotropic}. On Human3.6M, we report the FID realism metric with the same action classifier from~\cite{barquero2023belfusion}. See \supp for formal metric definitions.

\begin{table*}[t]\footnotesize

\caption[Quantitative results on AMASS and Human3.6M]{
\textbf{Unconstrained Pose Forecasting Benchmark on AMASS and Human3.6M:} \ourmethod achieves the highest diversity among diffusion and flow matching methods while reducing bone stretching by at least 37\% over all baselines. The best results are in \textbf{bold}, second-best \underline{underlined} (VAEs excluded as diversity is inflated by severe limb distortion~\cite{barquero2023belfusion, suncomusion, curreli2025nonisotropic}). Some metrics are unavailable  `-' for HumanMAC~\cite{chen2023humanmac}, as no AMASS checkpoint is released, values adopted from \cite{curreli2025nonisotropic}. Constrained approaches excluded (\cref{sec:relatedwork:hmp}).

}
\vspace{-0.25cm}
\centering
\setlength{\tabcolsep}{2.2pt}
\resizebox{\textwidth}{!}{%
\begin{tabular}{c  p{2.5cm}  r  rr r  r r H  r  r r @{\hspace{8pt}} r  rr r  r r  r r  r r}
\toprule
\multicolumn{2}{c}{} & \multicolumn{10}{c}{\textbf{AMASS}~\cite{mahmood2019amass}} & \multicolumn{10}{c}{\textbf{Human3.6M}~\cite{Ionescu2014}} \\
\cmidrule(lr){3-12} \cmidrule(lr){13-22}
\multicolumn{2}{c}{} & \multicolumn{1}{c}{\makebox[0pt][c]{Diversity $\uparrow$}} & \multicolumn{3}{c}{Precision $\downarrow$} & \multicolumn{3}{c}{\begin{tabular}[b]{@{}c@{}}Multimodal\\GT $\downarrow$\end{tabular}} & \multicolumn{1}{c}{\makebox[3.6em][c]{Realism $\downarrow$}} & \multicolumn{2}{c}{\begin{tabular}[b]{@{}c@{}}Body\\Realism $\downarrow$\end{tabular}} & \multicolumn{1}{c}{Div. $\uparrow$} & \multicolumn{3}{c}{Precision $\downarrow$} & \multicolumn{2}{c}{\begin{tabular}[b]{@{}c@{}}Multimodal\\GT $\downarrow$\end{tabular}} & \multicolumn{2}{c}{Realism $\downarrow$} & \multicolumn{2}{c}{\begin{tabular}[b]{@{}c@{}}Body\\Realism $\downarrow$\end{tabular}} \\
\cmidrule(lr){3-3} \cmidrule(lr){4-6} \cmidrule(lr){7-9} \cmidrule(lr){10-10} \cmidrule(lr){11-12} \cmidrule(lr){13-13} \cmidrule(lr){14-16} \cmidrule(lr){17-18} \cmidrule(lr){19-20} \cmidrule(lr){21-22}
Type & Method
& APD & ADE & MAE & FDE & MMADE & MMFDE & APDE & CMD & str & jit
& APD & ADE & MAE & FDE & MMADE & MMFDE & CMD & FID & str & jit \\
\midrule
Alg & ZeroVelocity
& 0.000 & 0.755 & 7.779 & 0.992 & 0.814 & 1.015 & 9.292 & 39.262 & \textcolor{gray}{0.00} & \textcolor{gray}{0.00}
& 0.000 & 0.597 & 6.753 & 0.884 & 0.683 & 0.909 & 22.812 & 0.606 & \textcolor{gray}{0.00} & \textcolor{gray}{0.00} \\
\midrule
\multirow{4}{*}{VAE}
& TPK \cite{walker2017pose}
& 9.283 & 0.656 & 10.191 & 0.675 & 0.658 & 0.674 & 2.265 & 17.127 & 7.34 & 0.34
& 6.723 & 0.461 & 8.056 & 0.560 & 0.522 & 0.569 & 6.326 & 0.538 & 6.69 & 0.24 \\
& DLow \cite{yuan2020dlow}
& 13.170 & 0.590 & 8.510 & 0.612 & 0.618 & 0.617 & 4.243 & 15.185 & 8.41 & 0.40
& 11.741 & 0.425 & 6.856 & 0.518 & 0.495 & 0.531 & 4.927 & 1.255 & 7.67 & 0.28 \\
& GSPS \cite{mao2021generating}
& 12.465 & 0.563 & 9.045 & 0.613 & 0.609 & 0.633 & 4.678 & 18.404 & 6.65 & 0.29
& 14.757 & 0.389 & 7.171 & 0.496 & 0.476 & 0.525 & 10.758 & 2.103 & 4.83 & 0.19 \\
& DivSamp \cite{dang2022diverse}
& 24.724 & 0.564 & 8.027 & 0.647 & 0.623 & 0.667 & 15.837 & 50.239 & 11.17 & 0.82
& 15.310 & 0.370 & 6.257 & 0.485 & 0.475 & 0.516 & 11.692 & 2.083 & 6.16 & 0.23 \\
\midrule
\multirow{5}{*}{DM}
& HumanMAC \cite{chen2023humanmac}
& 9.321 & 0.511 & --- & 0.554 & 0.593 & 0.591 & --- & --- & --- & ---
& 6.301 & 0.369 & 6.167 & 0.480 & 0.509 & 0.545 & --- & --- & 4.01 & 0.46 \\
& BeLFusion \cite{barquero2023belfusion}
& 9.376 & 0.513 & 7.125 & 0.560 & 0.569 & 0.585 & \textbf{1.977} & 16.995 & 7.19 & 0.34
& 7.602 & 0.372 & 6.107 & 0.474 & \bfseries 0.473 & \underline{0.507} & 5.988 & 0.209 & 5.39 & 0.17 \\
& CoMusion \cite{suncomusion}
& \underline{10.519} & 0.494 & 6.720 & 0.546 & 0.578 & \underline{0.583} & \underline{2.036} & \underline{10.655} & 4.10 & 0.41
& \underline{7.632} & 0.350 & 5.904 & 0.458 & 0.494 & \bfseries 0.506 & \underline{3.202} & \underline{0.102} & 4.61 & 0.41 \\
& \textcolor{gray}{CoMusion$^\dagger$} \cite{suncomusion}
& \textcolor{gray}{10.848} & \textcolor{gray}{0.494} & \textcolor{gray}{6.715} & \textcolor{gray}{0.547} & \textcolor{gray}{0.469} & \textcolor{gray}{0.466} & \textcolor{gray}{2.328} & \textcolor{gray}{9.636} & \textcolor{gray}{4.04} & \textcolor{gray}{0.25}
& \textcolor{gray}{---} & \textcolor{gray}{---} & \textcolor{gray}{---} & \textcolor{gray}{---} & \textcolor{gray}{---} & \textcolor{gray}{---} & \textcolor{gray}{---} & \textcolor{gray}{---} & \textcolor{gray}{---} & \textcolor{gray}{---} \\
& \skeldiffshort~\cite{curreli2025nonisotropic}
& 9.456 & \underline{0.480} & \underline{6.124} & \underline{0.545} & \bfseries 0.561 & \bfseries 0.580 & 2.067 & 11.417 & \underline{3.15} & \underline{0.20}
& 7.249 & \underline{0.344} & \underline{5.556} & \underline{0.450} & \underline{0.487} & 0.512 & 4.178 & 0.123 & \underline{3.90} & \underline{0.16} \\
\midrule
\midrule
\multirow{1}{*}{FM} & \textbf{\ourmethod}
& \bfseries 11.023 & \bfseries 0.477 & \bfseries 5.931 & \bfseries 0.538 & \underline{0.566} & \bfseries 0.580 & 2.134 & \bfseries 10.571 & \bfseries 1.88 & \bfseries 0.17
& \bfseries 8.309 & \bfseries 0.343 & \bfseries 5.360 & \bfseries 0.449 & 0.490 & 0.512 & \bfseries 2.839 & \bfseries 0.077 & \bfseries 2.44 & \bfseries 0.15 \\
\bottomrule
\end{tabular}%
}
\raggedright
{\scriptsize
$^\dagger$ Official AMASS model is trained on train+val and evaluated on a 0.5 multimodal threshold instead of 0.4, thus not directly comparable. Retrained model above.}

\vspace{-0.4cm}
\label{tab:main}
\end{table*}

\begin{table}[t]\scriptsize
\centering

\caption[Results on Ego-Exo4D]{
\textbf{Ego-Exo4D~\cite{Grauman_2024_CVPR}:} This is the first SHMP benchmark on Ego-Exo4D (2\,s$\to$6\,s), we retrain all methods. \ourmethod{} achieves top precision and 40\% less bone stretching while maintaining near-top diversity on this real-world dataset.  Full baselines and metrics reported in \supp \cref{tab:supp_main_egoexo4d_nonunified}.
}
\label{tab:main_egoexo4d_indomain}
\vspace{-0.25cm}
\setlength{\tabcolsep}{2.0pt}
\resizebox{\columnwidth}{!}{
\begin{tabular}{p{3cm} r rrr r rr}
\toprule
& \multicolumn{1}{c}{Div. $\uparrow$} & \multicolumn{3}{c}{Precision $\downarrow$} & \multicolumn{1}{c}{Real. $\downarrow$} & \multicolumn{2}{c}{B.~Real. $\downarrow$}\\
\cmidrule(lr){2-2} \cmidrule(lr){3-5} \cmidrule(lr){6-6} \cmidrule(lr){7-8}
Method & APD & ADE & MAE & FDE & CMD & str & jit \\
\midrule
ZeroVelocity & 0.000 & 0.512 & 5.836 & 0.619 & 25.07 & \textcolor{gray}{0.00} & \textcolor{gray}{0.00} \\
\midrule
BeLFusion~\cite{barquero2023belfusion} & 4.704 & 0.382 & 5.484 & 0.367 & 17.67 & 5.18 & \textbf{0.33} \\
CoMusion~\cite{suncomusion} & 5.306 & 0.380 & 4.919 & 0.347 & \textbf{9.26} & 3.24 & 0.65 \\
\skeldiff~\cite{curreli2025nonisotropic} & 5.442 & \underline{0.375} & \underline{4.787} & \underline{0.345} & \underline{10.21} & \underline{2.45} & 0.47 \\
EquiFusion$^\dagger$~\cite{curreli2026equifusion} & \textbf{6.368} & 0.430 & 5.140 & 0.365 & 21.63 & \textcolor{gray}{0.00} & \textcolor{gray}{0.00} \\
\midrule
\textbf{\ourmethod} & \underline{5.798} & \textbf{0.367} & \textbf{4.618} & \textbf{0.338} & 11.08 & \textbf{1.45} & \underline{0.41} \\
\bottomrule
\end{tabular}
}
\raggedright
{
$^\dagger$EquiFusion is a constrained method and has perfect body realism by design.
}

\vspace{-0.25cm}
\end{table}

\paragraph{Implementation Details} 
\ourmethod{} operates on the latent space of \skeldiff{}~\cite{curreli2025nonisotropic} with $w{=}2$, $k{=}16$ on AMASS and $k{=}20$ on H36M (ablated by estimating $\hat{M}$, see \supp). For the same trained model, we evaluate with a 23-NFE default Euler solver (\textit{Ours}) and few-step 7-NFE on grid-aligned nodes (\textit{Fast}).
Training details in the \supp.

\subsection{Comparisons}

We follow the 3D cartesian evaluation protocol as~\cite{barquero2023belfusion}. We first go over the \textit{unconstrained} pose forecasting methods we compare against. In \cref{tab:main}, we compare against VAE approaches: TPK~\cite{walker2017pose}, DLow~\cite{yuan2020dlow}, GSPS~\cite{mao2021generating}, and DivSamp~\cite{dang2022diverse}. Results show they achieve high diversity but at the cost of physically implausible forecasts. We compare against diffusion methods including  HumanMAC~\cite{chen2023humanmac}, BeLFusion~\cite{barquero2023belfusion}, CoMusion~\cite{suncomusion}, and SkeletonDiffusion~\cite{curreli2025nonisotropic}. For fair comparison, we use publicly available checkpoints when available. We retrain CoMusion~\cite{suncomusion} on AMASS as its public checkpoint was trained on combined train/val splits with a non-standard multimodal threshold.

Overall, \ourmethod beats diffusion methods on all four datasets. On AMASS, we achieve 4.8\% higher APD,~15--40\% improvement in body realism metrics, and 0.6\% improvement in ADE compared to the 2nd best competitors (\cref{tab:main}). Likewise, we see a similar improvement on Human3.6M (\cref{tab:main}), where our method outperforms the next best methods by 8.9\% in APD, 6--37\% in body realism, and 25\% in realism FID. 
On Ego-Exo4D (\cref{tab:main_egoexo4d_indomain}), we retrain all methods from scratch and additionally include the \textit{constrained} method EquiFusion, which assumes a known skeleton (\cref{sec:relatedwork:hmp}). \ourmethod achieves the best precision across all metrics, with 40\% to 72\% better bone stretching and the best diversity among unconstrained methods.
 EquiFusion is more diverse, but 17\% less precise and with nearly twice the CMD, hinting that constrained models may suffer more from noisy real-world training data.
 On zero-shot 3DPW, it also reaches the highest diversity among diffusion methods with the best ADE and bone stretching (\supp \cref{tab:supp_main_3dpw}).
 Multimodal coverage cannot be quantified reliably with the multimodal GT, whose futures are borrowed from other sequences with a similar last pose and can thus be discontinuous and mismatch the observed body~\cite{barquero2023belfusion}. Additionally, one third of AMASS test samples have a single MMGT i.e. a single mode equal to the GT. 
 Therefore \cref{fig:qualitative} illustrates it qualitatively: our forecasts capture the rare GT mode while remaining diverse, whereas the closest competitors miss it or show body realism defects.

\paragraph{Ablation Study}

We ablate each component of \ourmethod{} on AMASS (\cref{tab:ablation_amass}). 
Swapping latent DDIM for velocity flow matching at 23~NFE increases diversity but worsens precision and body realism.
Predicting the clean target instead of the velocity improves body realism, and the $L_1$ clean loss gives the lowest bone stretch and jitter among the loss formulations.
We further add on discretized grid training, relaxed flow matching, and the final multi-winning hypotheses objective, where relaxation strongly increases diversity and multiple winners reduce bone stretching and jitter. 
Here we see that $L_1$ leads to not only better body realism, but also better precision, while the diversity of $L_2$ is paired with poor precision. 
Indeed, $L_1$ norm pushes towards the conditional median (i.e. each site coordinate is close to a supervised point in latent space) with a non-vanishing gradient even very close to the target mode, leading to higher precision. 
Additionally, boundary points are supervised less aggressively, allowing even sparsely supervised noise points to translate into structurally realistic forecasts.
At matched $\ncands$ and 23~NFE, pairing the same relaxation with deterministic DDIM~\cite{song2020denoising} also increases diversity, but our flow matching formulation improves every metric, notably diversity and bone stretch.
\supp further shows how $\ncands$, $\ntopwinners$ and $\ncands/\ntopwinners$ trade diversity against realism (\cref{fig:supp_kw_relaxation,fig:supp_kw_ratio}), that our diversity persists after discarding samples with high bone stretch (\cref{fig:supp_bone_stretch_threshold}), and that a nonisotropic prior~\cite{curreli2025nonisotropic} does not improve results (\cref{tab:supp_prior_noise}), as the objective and not the prior leads diversity.
The supplementary video shows more samples, interpolation in noise space, and controlling trajectories by  optimizing 3D control points for the noise.

\begin{table}[t]\scriptsize

\caption[Component ablation study on AMASS]{\textbf{Ablation study on AMASS~\cite{mahmood2019amass}:} Clean-target prediction improves body realism, a relaxed objective increases diversity, and multiple winning hypotheses further improve body realism. Each ablation is evaluated under deterministic $23$-NFE integration.
Full metrics are in \cref{tab:supp_ablation_full} of the supplementary.}
\label{tab:ablation_amass}
\vspace{-0.25cm}
\centering
\setlength{\tabcolsep}{1.81pt}
\resizebox{\columnwidth}{!}{
\begin{tabular}{@{}l@{\hspace{2pt}} r rrr r rr@{}}
\toprule
Method & APD & ADE & MAE & FDE & CMD & str & jit \\
\midrule
Latent DDIM ($\ncands{=}1$) & 6.287 & 0.488 & 6.182 & 0.582 & 14.668 & 2.67 & 0.18 \\
\midrule
Velocity FM ($\vel{}$) \cref{eq:vel_loss} & 7.026 & 0.498 & 6.612 & 0.573 & 12.322 & 4.17 & 0.27 \\
\quad $\latent$-target, $\vel{}$-loss w. $L_2$ & 8.683 & 0.499 & 6.093 & 0.557 & 11.039 & 1.92 & 0.20 \\
\quad $\latent$-target, $\latent$-loss  \cref{eq:clean_loss} w. $L_2$ & 7.714 & 0.488 & 6.176 & 0.560 & 11.609 & 2.36 & 0.20 \\
+ $\latent$-target, $\latent$-loss \cref{eq:clean_loss} w. $L_1$ & 6.815 & 0.484 & 6.056 & 0.569 & 14.123 & \underline{1.89} & \underline{0.17} \\
+ Discrete train grid \cref{eq:warped_discrete_grid} & 6.190 & \textbf{0.477} & 6.001 & 0.571 & 16.223 & 1.90 & \textbf{0.14} \\
+ Relaxed FM ($\ntopwinners{=}1$) \cref{eq:best_of_k_loss} & \underline{11.491} & \textbf{0.477} & \underline{5.933} & \textbf{0.536} & \underline{10.411} & {2.08} & {0.18} \\
\midrule
\textbf{+ Multi-Win. ($\ntopwinners{=}2$, Ours)} \cref{eq:top_m_loss} & 11.023 & \textbf{0.477} & \textbf{5.931} & \underline{0.538} & 10.571 & \textbf{1.88} & \underline{0.17} \\
\quad \textit{w. $L_2$ loss instead of $L_1$} & \textbf{13.228} & 0.493 & 6.077 & 0.547 & \textbf{8.277} & 2.23 & 0.23 \\
\midrule
\textcolor{gray}{Relaxed latent DDIM ($\ntopwinners{=}1$)} & \textcolor{gray}{10.617} & \textcolor{gray}{0.484} & \textcolor{gray}{6.077} & \textcolor{gray}{0.542} & \textcolor{gray}{10.686} & \textcolor{gray}{2.54} & \textcolor{gray}{0.21} \\
\bottomrule
\end{tabular}
}

\vspace{-0.46cm}
\end{table}

\begin{figure*}[t]
    \centering
    \includegraphics[width=\textwidth]{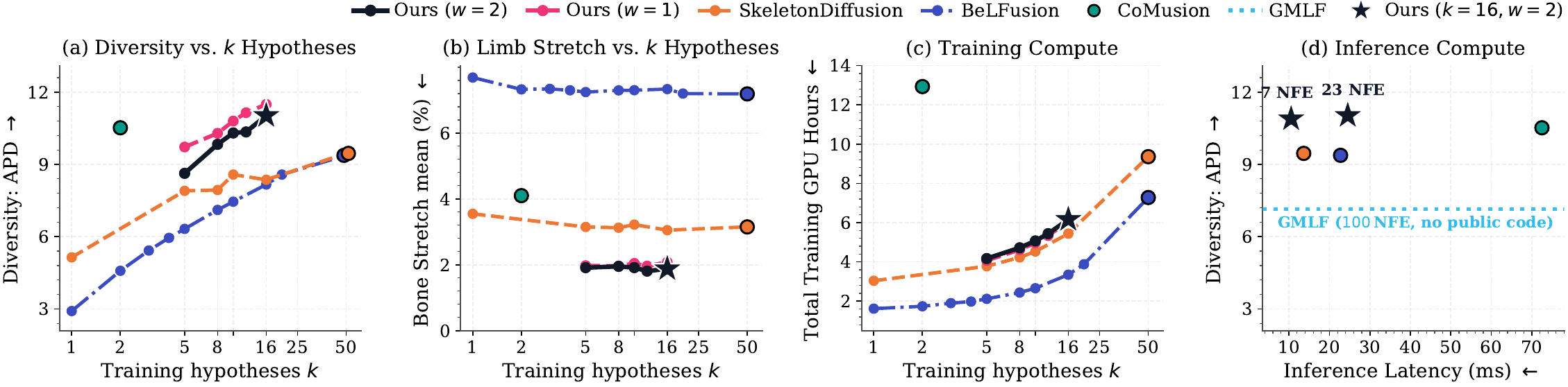}
    \vspace{-0.60cm}
    \caption[Multi-hypothesis training trade-offs and compute vs. diversity on AMASS]{\textbf{Training hypotheses $\ncands$ (a, b), training cost (c), and inference cost (d) on AMASS: \ourmethod outperforms diffusion models in diversity and realism at every number of hypotheses, with faster training and faster inference in the few-step regime.} 
    All curves are computed by us on a single H100 GPU, \gmlf~\cite{Gaussmix_Ma_2026_CVPR} is reported from its paper (no public code). 
Full analysis in \supp{}~\cref{tab:supp_efficiency_full}.
}
    \label{fig:metrics_vs_k}
    \label{fig:training_tradeoffs}
    \label{fig:inference_efficiency}
    \vspace{-0.25cm}
\end{figure*}

\paragraph{Efficient Training and Inference}

In comparison to other diffusion approaches that use a relaxed objective~\cite{barquero2023belfusion, curreli2025nonisotropic, suncomusion}, VoronoiFlow not only achieves better diversity \textit{and} realism, but can do so with fewer hypotheses during training. \cref{fig:metrics_vs_k} reports results for training with a varying number of hypotheses $k$. For our method, we vary $k$ in $[5, 16]$, as we assume this to be a reasonable average number of motion modes (\cref{sec:method:regularity}). By design, latent diffusion methods use $k = 50$, while CoMusion, which uses $k=2$, operates on input space leading to significantly increased training times so we do not explore higher values (\cref{fig:metrics_vs_k}c). Results in \cref{fig:metrics_vs_k}a and \cref{fig:metrics_vs_k}b show that even at lower values of $k$, VoronoiFlow outperforms the diffusion methods in both diversity and body realism (bone stretch). Our method offers reduced training time and costs without having to significantly give up forecasting performance.          
Thanks to straighter trajectories (\cref{sec:method:regularity}, \supp \cref{fig:supp_straightness}), \ourmethod's diversity remains nearly the same when dropping NFE from 23 to 7 (\cref{fig:inference_efficiency}d).
In contrast, the flow-matching baseline \gmlf requires 100~NFE (our samplers need 77\% and 93\% fewer) in order to attain a much lower diversity score. See \cref{tab:supp_efficiency_full} for further inference and training runtime comparisons.
\begin{table}[t]\scriptsize

\caption[]{\textbf{Drop-in replacement for latent diffusion: \ourmethod{} improves diversity and realism in all settings, without hyperparameter tuning.} We train on AMASS at target fps and evaluate zero-shot on 3DPW (60fps) and Ego-Exo4D(10fps). $\Delta$ is the relative change after applying \ourmethod{} (positive is better). EquiFusion has perfect body realism by design. Full baselines reported in \supp \cref{tab:supp_main_3dpw}, \cref{tab:supp_main_egoexo4d_nonunified}.
}
\label{tab:transfer}
\vspace{-0.25cm}  
\centering
\setlength{\tabcolsep}{1.1pt}
\resizebox{\columnwidth}{!}{%
\begin{tabular}{@{}l@{\hspace{2pt}} rrrrr rrrrr@{}}
\toprule
& \multicolumn{5}{c}{3DPW (zero-shot)} & \multicolumn{5}{c}{Ego-Exo4D (zero-shot)} \\
\cmidrule(lr){2-6} \cmidrule(lr){7-11}
Method & APD & ADE & MAE & CMD & str
& APD & ADE & MAE & CMD & str \\
\midrule
\skeldiff~\cite{curreli2025nonisotropic}
& 9.814 & 0.472 & 6.025 & 10.474 & 3.02
& 5.878 & 0.535 & 8.630 & 9.36 & 10.89 \\
\quad + \textbf{\ourmethod}
& 11.300 & 0.469 & 5.956 & 8.616 & 2.00
& 6.023 & 0.506 & 8.456 & 8.16 & 9.75 \\
\rowcolor{gray!15} \textit{$\Delta$ (\%)}
& \textbf{15\%} & \textbf{0.6\%} & \textbf{1.1\%} & \textbf{18\%} & \textbf{34\%}
& \textbf{2\%} & \textbf{5\%} & \textbf{2\%} & \textbf{13\%} & \textbf{10\%} \\
\midrule
BeLFusion~\cite{barquero2023belfusion}
& 9.737 & 0.501 & 6.737 & 15.166 & 6.68
& 5.980 & 0.433 & 6.647 & 14.35 & 8.63 \\
\quad + \textbf{\ourmethod}
& 10.965 & 0.525 & 6.843 & 12.235 & 6.01
& 6.765 & 0.465 & 6.923 & 13.20 & 8.32 \\
\rowcolor{gray!15} \textit{$\Delta$ (\%)}
& \textbf{13\%} & -5\% & -1.6\% & \textbf{19\%} & \textbf{10\%}
& \textbf{13\%} & -7\% & -4\% & \textbf{8\%} & \textbf{4\%} \\
\midrule
EquiFusion~\cite{curreli2026equifusion}
& 8.200 & 0.472 & 5.786 & 12.042 & 0.00
& 7.840 & 0.476 & 6.525 & 21.98 & 0.00 \\
\quad + \textbf{\ourmethod}
& 10.349 & 0.483 & 5.686 & 9.513 & 0.00
& 9.435 & 0.460 & 6.372 & 21.87 & 0.00 \\
\rowcolor{gray!15} \textit{$\Delta$ (\%)}
& \textbf{26\%} & -2\% & \textbf{1.7\%} & \textbf{21\%} & 0.0\%
& \textbf{20\%} & \textbf{3\%} & \textbf{2\%} & \textbf{0.5\%} & 0.0\% \\
\bottomrule
\end{tabular}%
}

\vspace{-0.27cm}
\end{table}
\begin{table}[t]\scriptsize
\centering

\caption{\textbf{Drop-in replacement for latent diffusion, few-step regime on AMASS: with 7~NFE, \ourmethod{} trains and samples faster} than diffusion models on the same latent space, with higher diversity and realism. We measure generative training only, as autoencoders are fixed but for CoMusion (input space diffusion), totals in \cref{fig:metrics_vs_k}c. Single H100, CoMusion and GMLF (no public code, constrained approach) as references. }
\label{tab:fast}
\vspace{-0.25cm}
\setlength{\tabcolsep}{1.2pt}
\resizebox{\columnwidth}{!}{%
\begin{tabular}{@{}l@{\hspace{2pt}} r r r r r r r r@{}}
\toprule
& \multicolumn{3}{c}{Cost} & \multicolumn{5}{c}{AMASS} \\
\cmidrule(lr){2-4} \cmidrule(lr){5-9}
Method & NFE & Inf.\ (ms) & Train (h) & APD $\uparrow$ & ADE $\downarrow$ & MAE $\downarrow$ & CMD $\downarrow$ & str $\downarrow$ \\
\midrule
CoMusion~\cite{suncomusion} & 10 & 72.50 & 12.93 & 10.519 & 0.494 & 6.720 & 10.655 & 4.10 \\
\gmlf~\cite{Gaussmix_Ma_2026_CVPR} & 100 & n/a & n/a & 7.144 & 0.461 & n/a & 8.579 & n/a \\
\midrule
\skeldiffshort~\cite{curreli2025nonisotropic} & 10 & 13.64 & 7.18 & 9.456 & \textbf{0.480} & 6.124 & 11.417 & 3.15 \\
\quad + \textbf{\ourmethod{} Fast} & 7 & \textbf{10.53} & \textbf{3.98} & \textbf{10.886} & 0.482 & \textbf{5.999} & \textbf{10.973} & \textbf{1.88} \\
\midrule
BeLFusion~\cite{barquero2023belfusion} & 10 & 22.75 & 6.37 & 9.376 & \textbf{0.513} & \textbf{7.125} & 16.995 & 7.19 \\
\quad + \textbf{\ourmethod{} Fast} & 7 & \textbf{15.99} & \textbf{2.31} & \textbf{12.641} & 0.546 & 7.198 & \textbf{13.391} & \textbf{6.95} \\
\midrule
EquiFusion~\cite{curreli2026equifusion} & 10 & 8.67 & 3.43 & 8.241 & \textbf{0.496} & 6.214 & 13.097 & 0.00 \\
\quad + \textbf{\ourmethod{} Fast} & 7 & \textbf{6.41} & \textbf{1.83} & \textbf{9.548} & 0.505 & \textbf{6.096} & \textbf{11.968} & 0.00 \\
\bottomrule
\end{tabular}%
}

\vspace{-0.25cm}
\end{table}

\paragraph{Drop-In Replacement for Latent Diffusion}

\ourmethod{} is latent space-agnostic and serves as a drop-in replacement for latent diffusion, consistently improving zero-shot generalization to unseen datasets without hyperparameter tuning.
To show this, we train three diffusion methods~\cite{barquero2023belfusion, curreli2026equifusion, curreli2025nonisotropic} on AMASS at the target frame rate and evaluate them zero-shot. We compare the original diffusion models against ones trained with VoronoiFlow. We freeze each method's pretrained autoencoder, reuse its denoiser network, and modify only the training objective. 

When trained with VoronoiFlow, both SkeletonDiffusion and EquiFusion (a constrained approach~\cref{sec:relatedwork:hmp} that operates in an equivariant latent space) exhibit substantial gains across all zero-shot diversity and realism metrics on both benchmarks. For BeLFusion, VoronoiFlow also improves diversity and realism, but regresses a few percent in precision. We attribute this to BeLFusion's design of disentangling the behavioral latent space from the observed pose~\cite{barquero2023belfusion}: our objective encourages diversity across behaviors, but without a strong conditioning on the past it moves away from modes required for precision. 
In the few-step regime on AMASS (\cref{tab:fast}), \ourmethod{} reduces generative training time by 45--64\% and sampling time by 23--30\% compared to each original diffusion model, with higher diversity and realism.
On the compact EquiFusion model, generating 50 forecasts takes 6.4\,ms on a single H100 GPU, the lowest latency among all measured methods.

\section{Conclusion}
\label{sec:conclusion}

We introduced \ourmethod{}, a latent flow matching framework where multimodal diversity and anatomical realism emerge from relaxing the training objective across hypotheses rather than from tailored priors.
By partitioning the Gaussian noise space into contiguous mode regions that map onto Voronoi mode cells, it retains rare future modes.
A drop-in replacement for latent diffusion, it needs $3\times$ fewer training hypotheses, cuts generative training time by 45--64\%, and requires as few as 7--23 function evaluations without retraining, while achieving the best diversity--realism trade-off on AMASS, Human3.6M, zero-shot 3DPW, and long-horizon Ego-Exo4D.
Future work could extend this noise-space partitioning analysis to other deterministic samplers and scale the number of hypotheses for long-term forecasting.

\section*{LLM Usage Statement}
We used large language model (LLM) tools in this work as follows. All outputs were reviewed and verified by the authors, who take full responsibility for the content.
\textbf{Tools.} An agentic LLM-based coding and writing assistant (an organization-internal tool built on a commercial LLM).
\textbf{Code and experiments.} The assistant helped implement parts of the training, evaluation and plotting code, and helped configure, launch and monitor experiments. All experimental design decisions were made by the authors, and all reported numbers come from the authors' evaluation pipeline and were checked against the raw evaluation outputs.
\textbf{Figures and tables.} The assistant helped write plotting scripts, lay out figures, and check consistency of tables with evaluation logs. Qualitative figures show model outputs, not AI-generated images.
\textbf{Writing.} The assistant was used for grammar and typo correction, consistency checks between text, tables and figures, rephrasing of author-written text for creativity, and LaTeX formatting. The scientific claims, method and theory are written by the authors.

\end{document}